\PassOptionsToPackage{table,dvipsnames}{xcolor}
\documentclass[11pt,a4paper]{google}
\usepackage[authoryear,sort&compress,round]{natbib}
\usepackage{multirow,arydshln}
\usepackage[ruled,vlined,linesnumbered]{algorithm2e}
\usepackage{float,placeins}
\usepackage{bookmark}
\usepackage{xurl}
\usepackage{fontawesome5}
\usepackage{etoolbox}

\def\eqref#1{(\ref{#1})}

\providecommand{\Description}[1]{}
\newcommand{\awae}{H^{A}}
\newcommand{\Adm}{\mathrm{Adm}}
\newcommand{\grft}{G-RFT}

\definecolor{grftblue}{HTML}{4263B5}
\hypersetup{colorlinks=true,linkcolor=grftblue,citecolor=grftblue,urlcolor=grftblue,
  pdftitle={Scaling Trajectory Evolution for Long-Horizon Search Agents},
  pdfauthor={Jiajie Jin, Shihong Yi, Zhuohui Sheng, Binze Hu, Yujia Chen, Xinyu Yang, Guanting Dong, Yuyang Hu, Xiaoxi Li, Senjie Jin, Tao Gui, Qi Zhang, Yutao Zhu, Zhicheng Dou}}
\setlist[itemize,enumerate]{leftmargin=*,labelindent=0pt,itemindent=0pt,listparindent=0pt,topsep=3pt}

\title{Scaling Trajectory Evolution for Long-Horizon Search Agents}

\renewcommand{\Affilfont}{\normalfont\fontsize{10}{13}\selectfont}
\author{Jiajie~Jin\textsuperscript{1,*}, Shihong~Yi\textsuperscript{2,*}, ZhuoHui~Sheng\textsuperscript{2}, Binze~Hu\textsuperscript{2}, Yujia~Chen\textsuperscript{2},
Xinyu~Yang\textsuperscript{1}, Guanting~Dong\textsuperscript{1},
\protect\newline
Yuyang~Hu\textsuperscript{1}, Xiaoxi~Li\textsuperscript{1}, Senjie~Jin\textsuperscript{2},
Tao~Gui\textsuperscript{2}, Qi~Zhang\textsuperscript{2}, Yutao~Zhu\textsuperscript{1}, Zhicheng~Dou\textsuperscript{1,\textdagger}}
\affil{\textsuperscript{1}Gaoling School of Artificial Intelligence, Renmin University of China
\protect\newline
\textsuperscript{2}Fudan University
\protect\newline
{\fontsize{9}{12}\selectfont\textsuperscript{*}Equal contribution.\quad\textsuperscript{\textdagger}Corresponding author.}}
\patchcmd{\maketitle}{\begin{adjustwidth}{0pt}{24pt}}{\begin{adjustwidth}{0pt}{0pt}}{}{\PackageError{grft}{Title width patch failed}{Check the template's maketitle definition.}}
\renewcommand{\pafullname}{}
\renewcommand{\copyrightext}{}
\fancypagestyle{grftfirststyle}[firststyle]{%
  \fancyhead[L]{\includegraphics[height=35pt]{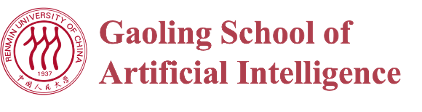}}%
  \fancyhead[R]{\footerfont\itshape 2026-12-09}%
}

\begin{abstract}
Large language models increasingly act as long-horizon search agents that gather evidence and coordinate tool use over many interaction turns. Training these agents relies on high-quality interaction trajectories, commonly synthesized through rejection sampling fine-tuning (RFT). Standard RFT generates and filters complete rollouts independently, repeatedly acquiring overlapping information without reusing intermediate progress to explore alternative decisions. We propose Graph-based Rejection Sampling Fine-Tuning (\grft{}), a framework that uses cross-trajectory experience to guide selective continuation. \grft{} extracts facts from tool observations and aligns semantically equivalent information in a cross-trajectory information graph while preserving each trajectory's complete interaction history. It then uses advantage-weighted action entropy to prioritize continuation points where subsequent actions differ in both semantics and observed returns. These returns account for answer correctness and the acquisition of relevant information beyond the retained prefix. From each selected point, \grft{} retains the parent prefix, generates a new suffix, and updates the graph to guide further exploration. Even trajectories with incorrect final answers contribute evidence for later selection. Synthesis uses a frozen generator without access to token probabilities, and filtered demonstrations are used for supervised fine-tuning. Across five search benchmarks, \grft{} raises average scores over RFT from 25.38 to 27.42 on Qwen3-8B and from 36.06 to 38.65 on Qwen3-14B, also outperforming RFT+ with LLM-based trajectory selection. At comparable synthesis cost, \grft{} produces approximately 1.9 times as many correct new trajectories as independent sampling. Further scaling analyses show continued gains in downstream performance and trajectory quality as the synthesis budget increases.
\end{abstract}

\begin{document}

\maketitle
\thispagestyle{grftfirststyle}
\par\vspace{1pt}
{\small\raggedright
\noindent\textcolor{grftblue}{\faGithub}\enspace
\href{https://github.com/ignorejjj/GRFT}{https://github.com/ignorejjj/GRFT}\par
\noindent\textcolor{grftblue}{\faEnvelope}\enspace Contact:
\href{mailto:jinjiajie@ruc.edu.cn}{\texttt{jinjiajie@ruc.edu.cn}},
\href{mailto:dou@ruc.edu.cn}{\texttt{dou@ruc.edu.cn}}\par}

\begin{figure}[!b]
\centering
\includegraphics[width=0.8\linewidth]{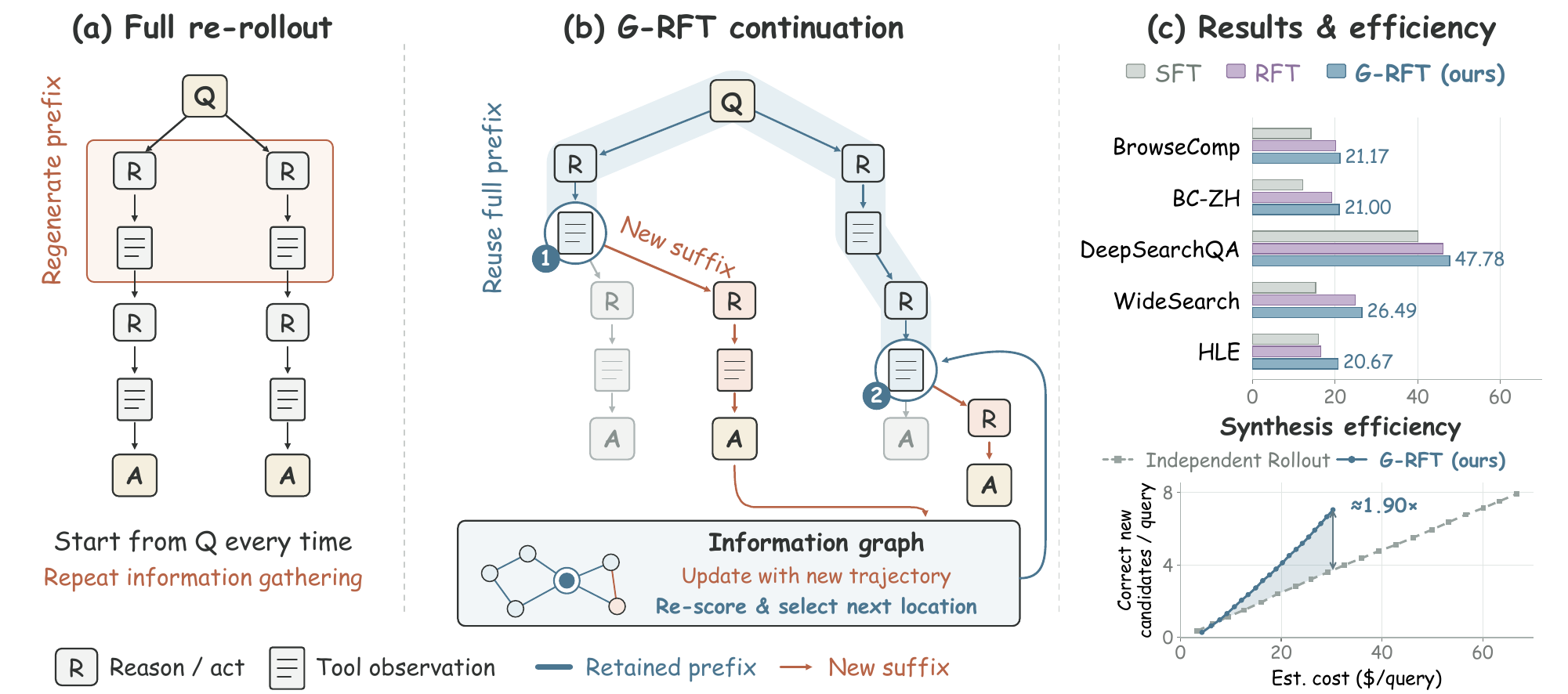}
\caption{Comparison of full re-rollout and graph-guided continuation. }
\label{fig:intro-comparison}
\end{figure}

\clearpage
\section{Introduction}
\label{sec:intro}

LLM agents have recently made substantial progress on long-horizon tasks such as deep information seeking and software development \citep{webdancer,sweagent}. These tasks require a model to gather information, revise its plan, and reach a solution over multiple interaction turns involving reasoning and tool use \citep{react}. This capability rests on high-quality interaction trajectories: beyond the final answer, they demonstrate how to turn tool feedback into effective subsequent decisions. Synthesizing long-horizon trajectories that exhibit sound reasoning and tool use efficiently is therefore a key problem in training long-horizon agents.

The prevailing way to obtain such trajectories is rejection sampling fine-tuning (RFT): sample $K$ complete trajectories per question, keep those that satisfy final-answer correctness and format constraints, and train on the survivors \citep{star,rest,rft}. Work built on this pipeline has sought stronger teacher models, larger sampling budgets, or process reward models that score intermediate steps to refine filtering \citep{prm}. However, whole-trajectory filtering cannot selectively revisit a poor intermediate decision while retaining useful task-solving progress. Moreover, because each candidate is generated independently from the question, different rollouts for the same query often acquire overlapping intermediate information before diverging. RFT pays to reacquire this shared intermediate information in each independent rollout.

A natural way to mitigate this is to continue the rollout from an intermediate position of an existing trajectory: keep the interaction prefix up to that point and regenerate the suffix, reusing the information already gathered in that prefix while exploring alternatives for the decisions that follow \citep{searchr2,websynthesis,toffee}. A long-horizon trajectory, however, offers tens to hundreds of candidate cut points, so resampling at every position is infeasible, and the success or failure of the trajectory as a whole says little about where to restart. We observe that the existing trajectories themselves provide evidence for this choice. As illustrated in Figure~\ref{fig:intro-comparison}, different rollouts for the same question frequently acquire overlapping intermediate information before diverging in their subsequent actions. This shared information provides a common anchor for comparing decisions across trajectories, while the action distribution and return differences that follow it reveal which positions exhibit behavioral divergence worth exploring further. The key question is thus how to organize these observations and turn them into a criterion for selecting where to resume generation.

Motivated by these observations, we propose \textbf{Graph-based Rejection Sampling Fine-Tuning (\grft{})}, a framework for efficiently synthesizing long-horizon agent trajectories. The central idea is to guide exploration with cross-trajectory experience while reusing the task-solving progress encoded in an existing prefix. Specifically, we construct a \textbf{Cross-Trajectory Information Graph} that aligns shared intermediate information and records the actions and returns that follow it. Building on this graph, \grft{} introduces two components: (1) \textbf{Advantage-Weighted Location Selection}: to identify promising resumption points, we introduce \textbf{advantage-weighted action entropy}, which combines empirical action entropy with the magnitude of relative advantages to prioritize positions where subsequent behaviors diverge and lead to different outcomes. (2) \textbf{Iterative Trajectory Evolution}: to exploit newly acquired experience, we regenerate a suffix from the selected parent prefix, incorporate the resulting trajectory into the graph, and update the priorities of the remaining candidates. Even new trajectories with incorrect final answers inform later allocation through their actions and acquired information.
Synthesis keeps the generator frozen and requires no access to token probabilities. After evolution, initial and newly generated trajectories undergo the same admission and process-quality selection before supervised fine-tuning, allowing \grft{} to replace the sampling stage of an RFT pipeline.

We conduct comprehensive evaluations across five long-horizon search benchmarks using Qwen3-8B and Qwen3-14B \citep{qwen3}. As shown in Figure~\ref{fig:intro-comparison}(c), \grft{} matches or exceeds standard RFT on all five benchmarks, achieving average gains of 2.04 and 2.59 points, respectively. It also achieves higher average scores than RFT+, an enhanced baseline that uses an LLM to select the best candidate trajectory. Further scaling analyses show that, compared with Independent Rollout, \grft{} achieves higher sampling efficiency, stronger downstream performance, and improved trajectory quality at multiple comparable budgets, demonstrating that \grft{} can turn limited synthesis budgets into stronger long-horizon search agents through adaptive trajectory evolution.

In summary, our key contributions are as follows:
\begin{itemize}
    \item We systematically reveal two limitations of \textbf{whole-trajectory rejection sampling}: redundant reacquisition of shared intermediate information across rollouts and coarse control over intermediate decision quality. A pilot study characterizes cross-rollout information overlap and heterogeneous continuations, motivating selective prefix reuse.
    \item We propose a \textbf{Cross-Trajectory Information Graph} that aligns decisions through shared information, and introduce \textbf{advantage-weighted action entropy} to direct limited exploration budgets toward positions exhibiting both behavioral divergence and return differences.
    \item We introduce \textbf{Iterative Trajectory Evolution}, which enables prefix reuse during trajectory generation, offering a more efficient alternative to standard RFT.
    \item Experiments on \textbf{five challenging search benchmarks} demonstrate that \grft{} achieves higher average performance than RFT and RFT+ across two model backbones. Quantitative analyses of \textbf{sampling efficiency, downstream performance, and trajectory quality} further demonstrate its ability to scale trajectory synthesis efficiently, offering an effective strategy for training long-horizon search agents.
\end{itemize}

\FloatBarrier
\section{Preliminary}
\label{sec:prelim}

In this section, we formalize trajectory data synthesis and then use a pilot study to examine our motivation behind \grft{}.

\subsection{Trajectory Data Synthesis}
\label{sec:prelim-formal}

Given a question distribution $\mathcal D$ and a tool set $\mathcal T$, the generator $\pi_\theta$ samples interaction trajectories for a question $u\sim\mathcal D$. A trajectory $\tau$ consists of several interaction turns: at turn $t$ the model conditions on the complete pre-execution prefix $h_t=(a_1,o_1,\allowbreak\dots,a_{t-1},o_{t-1})$ to produce an action $a_t$, comprising a model response and any jointly issued tool calls. The observation $o_t$ collects the corresponding tool feedback and is empty for a terminal answer. The trajectory distribution is
\begin{equation}
\label{eq:traj}
P_\theta(\tau\mid u;\mathcal T)=\prod_{t=1}^{|\tau|}\underbrace{\pi_\theta\bigl(a_t\mid u,h_t\bigr)}_{\text{action}}\cdot\underbrace{P\bigl(o_t\mid a_t;\mathcal T\bigr)}_{\text{environment}}.
\end{equation}
Rejection sampling fine-tuning \citep{rft} samples $K$ trajectories $\{\tau_1,\allowbreak\dots,\allowbreak\tau_K\}$ independently per question, filters them by an admission criterion $\mathbb 1[\Adm(\tau_r)]$ composed of final-answer correctness and format constraints, and maximizes the supervised objective over the survivors:
\begin{equation}
\label{eq:rft}
\begin{gathered}
\mathcal J_{\mathrm{RFT}}(\theta')=\mathbb E_{u\sim\mathcal D}\,\mathbb E_{\{\tau_r\}\sim P_\theta(\cdot\mid u;\mathcal T)}\\\times\Bigl[\sum\nolimits_{r=1}^{K}\mathbb 1[\Adm(\tau_r)]\,\log P_{\theta'}(\tau_r\mid u;\mathcal T)\Bigr].
\end{gathered}
\end{equation}
Equation~\eqref{eq:rft} makes RFT's whole-trajectory design explicit: each candidate is sampled independently from the question and accepted or rejected as a complete trajectory. Consequently, RFT neither reuses intermediate information across candidates nor selectively explores alternatives from a promising prefix. We address these limitations by continuing generation from an existing trajectory's prefix.

\subsection{Shared Information and Action Diversity}
\label{sec:prelim-pilot}

To investigate whether independently sampled trajectories contain reusable intermediate information about alternative continuations, we analyze four trajectories from 1000 training queries.

\begin{figure}[!t]
\centering
\includegraphics[width=0.68\linewidth]{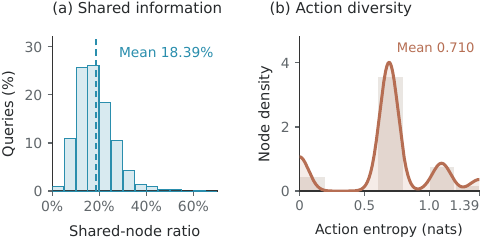}
\caption{(a) Shared-node ratios across trajectories. (b) Smoothed distribution of action entropy at shared nodes.}
\label{fig:pilot}
\end{figure}

\paragraph{Cross-Trajectory Information Overlap.} We identify facts acquired by at least two trajectories for the same question as shared information. As shown in Figure~\ref{fig:pilot}(a), these facts account for 18.39\% of the deduplicated information nodes per query, indicating substantial overlap in the information acquired across independent rollouts. \textbf{This cross-rollout overlap suggests reusing a completed prefix when exploring a new continuation.} Shared facts also provide a common reference for comparing subsequent exploration across different search histories.

\paragraph{Heterogeneous Continuation Choices.} To assess whether shared information is followed by different exploration directions, we group subsequent actions by semantic equivalence and compute their empirical action entropy. As shown in Figure~\ref{fig:pilot}(b), among all shared nodes with complete action classifications, 90.63\% exhibit positive entropy. Thus, \textbf{trajectories often pursue different continuations after acquiring shared information, providing empirical evidence about alternative exploration choices}. 

\FloatBarrier
\section{Methodology}
\label{sec:method}

\begin{figure}[!t]
\centering
\includegraphics[width=\linewidth]{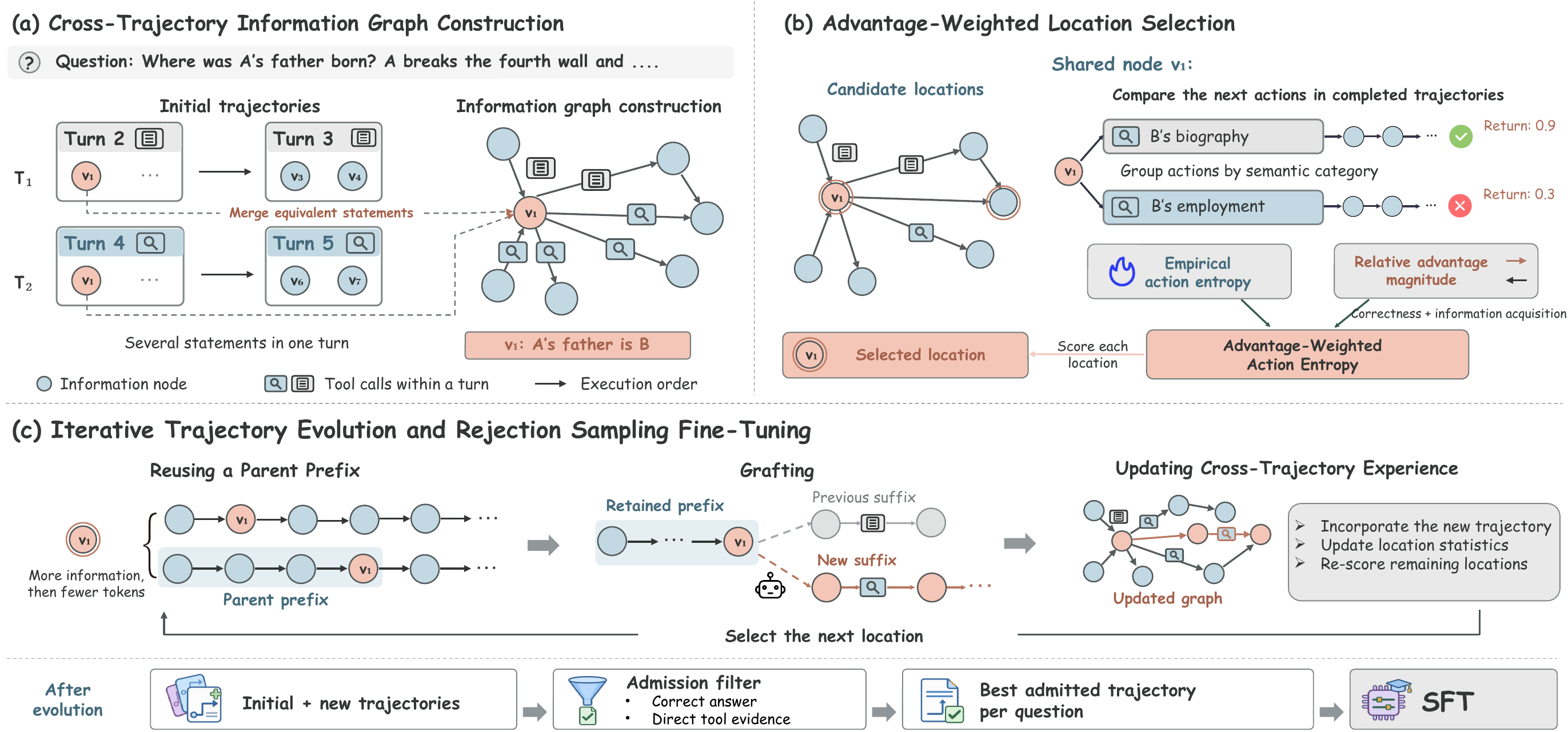}
\Description{Three open scenes show independent trajectories sharing a fact while retaining separate histories, comparison of the semantic actions and returns after that fact, and reuse of one complete parent prefix to generate a fresh suffix with a frozen generator. The new experience loops back to the graph. A separate final pipeline admits and ranks initial and new trajectories, retaining one complete demonstration per question for supervised fine-tuning.}
\caption{Overview of Graph-based Rejection Sampling Fine-Tuning.}
\label{fig:overview}
\end{figure}

In this section, we introduce \grft{} (Graph-based Rejection Sampling Fine-Tuning), an efficient trajectory sampling method guided by cross-trajectory experience. As illustrated in Figure~\ref{fig:overview}, \grft{} consists of three components:

\begin{itemize}
    \item \textbf{Cross-Trajectory Information Graph Construction (\S\ref{sec:graph})}. To compare subsequent exploration across trajectories with different search histories, we construct an information graph that aligns trajectories at shared nodes while preserving their complete histories.
    \item \textbf{Advantage-Weighted Location Selection (\S\ref{sec:select})}. To focus a limited resampling budget on promising locations, we rank candidates using advantage-weighted action entropy, which combines semantic action diversity with differences in their returns.
    \item \textbf{Iterative Trajectory Evolution (\S\ref{sec:evolve})}. To let new experience guide subsequent exploration, we reuse the complete parent prefix to generate a new suffix and update the graph with the resulting experience, then using high-quality trajectories for training.
\end{itemize}

\subsection{Cross-Trajectory Information Graph Construction}
\label{sec:graph}

The pilot study in Section~\ref{sec:prelim-pilot} shows that independently sampled trajectories for the same question often acquire shared information and then pursue different continuations. To use this experience to guide further sampling, we first need a common reference for comparing decisions made along different search paths. Trajectories may acquire the same fact at different interaction turns and with different accumulated histories. We therefore construct a cross-trajectory information graph organized around shared information. The construction proceeds in two steps: we first represent how each trajectory acquires information, and then align these representations at shared facts while preserving their complete histories. Figure~\ref{fig:overview}(a) illustrates the construction.

\subsubsection{\textbf{Representing Individual Trajectories}}
\label{sec:graph-representation}
To preserve how each trajectory gathers information, we represent its interaction history using information nodes and action edges. From the tool observations obtained at each interaction turn, we extract self-contained information statements and represent each statement as a node. A turn may yield several nodes, which together record what the agent learned at that turn.

Search actions label edges connecting the information nodes of successive interaction turns in execution order. The first action starts from a designated question node, ROOT. For trajectory $r$, let $a_{r,k}$ denote the action at interaction turn $k$ and $h_{r,k}$ its complete pre-execution prefix. We treat the reasoning and jointly issued tool calls in $a_{r,k}$ as one complete action. Each action retains its source position $(r,k)$ and complete pre-execution prefix $h_{r,k}$, preserving the context needed to resume generation from that decision.

\subsubsection{\textbf{Aligning Trajectories at Shared Information}}
\label{sec:graph-alignment}
To compare the exploration that follows shared information, we merge semantically equivalent information nodes from different trajectories into \textbf{shared nodes}. We identify potential matches by semantic similarity and assess their equivalence through entailment\citep{semanticuncertainty}.

A shared node links different search paths that have acquired the same information. In Figure~\ref{fig:overview}(a), for example, $\tau_1$ and $\tau_2$ establish that $v_1$ holds at interaction turns 2 and 4 respectively; merging these statements aligns the two trajectories at $v_1$. Their subsequent actions remain separate and linked to their respective source positions and complete prefixes. Shared information thus provides a common reference while each trajectory retains its own search history. The aligned actions and their observed returns provide the evidence for resampling location selection in Section~\ref{sec:select}.

\subsection{Advantage-Weighted Location Selection}
\label{sec:select}

With trajectories aligned through shared information, the next question is where to resume exploration under a limited budget. Our goal is to allocate this budget using the cross-trajectory experience recorded in the graph. Inspired by entropy-guided exploration and relative advantage estimation in reinforcement learning \citep{arpo,aepo,grpo}, we introduce \textbf{advantage-weighted action entropy} to prioritize candidate resampling locations exhibiting semantic action diversity and differences in observed returns.

\subsubsection{\textbf{Measuring Semantic Action Diversity}}
\label{sec:select-diversity}
At each shared node relevant to the question, we measure the semantic diversity of the continuation actions observed across trajectories, without accessing the generator's token probabilities. We retrieve the complete actions $a_{r,k}$ linked to that node using the source positions stored in the graph, and classify them by requested content and information-gathering strategy. Semantically equivalent actions belong to the same category. For example, the actions associated with shared node $v_1$ in Figure~\ref{fig:overview}(b) search for \emph{B's biography} and \emph{B's employment}. They request different content and therefore belong to different semantic categories.

Based on these categories, we estimate the empirical action entropy at each candidate location as
\begin{equation}
\label{eq:pdist}
H_m(c)=\sum_{a\in\mathcal A_c}p_m(a\mid c)\log\frac{1}{p_m(a\mid c)}.
\end{equation}
Here, $c$ indexes a candidate resampling location associated with a shared node, and $\mathcal A_c$ lists the semantic action categories observed there. Each trajectory contributes at most one action: its first eligible tool-using action after it acquires the shared information. The frequency \mbox{$p_m(a\mid c)=|\mathcal S_{m,a}(c)|/|\mathcal S_m(c)|$} is the fraction of these actions in category $a$. After $m$ resampling attempts, $\mathcal S_m(c)$ records their source positions $(r,k)$, and $\mathcal S_{m,a}(c)$ records those in category $a$.

\subsubsection{\textbf{Evaluating Exploration Effectiveness}}
\label{sec:select-advantages}
Beyond measuring exploration diversity, we also need to assess exploration effectiveness. Because a continuation can gather useful information even when its final answer is incorrect, we define a continuation return that combines answer correctness with the acquisition of relevant information missing from the retained prefix.

Let $\mathcal I_m$ denote the current graph's relevant reference facts, and $O^{(m)}_{r,k}$ and $F^{(m)}_r$ the facts trajectory $r$ directly obtains before the cut point and over the full trajectory, respectively. All sets are deduplicated using the graph. We define the continuation return as
\begin{equation}
\label{eq:return}
\begin{gathered}
g^{(m)}_{r,k}=\frac{\bigl|\bigl(F^{(m)}_r\setminus O^{(m)}_{r,k}\bigr)\cap\mathcal I_m\bigr|}
{\max\bigl\{1,\ \bigl|\mathcal I_m\setminus O^{(m)}_{r,k}\bigr|+D^{(m)}_{r,k}+E_{r,k}\bigr\}},
\\
R^{(m)}_{r,k}=\lambda\,y_r+(1-\lambda)\,g^{(m)}_{r,k},
\end{gathered}
\end{equation}
where $y_r\in\{0,1\}$ indicates final-answer correctness and $\lambda\in[0,1]$ balances the two components. The information acquisition score $g^{(m)}_{r,k}$ measures coverage of reference facts absent from the retained prefix. Since resampling retains the prefix, we penalize observations in the continuation that duplicate reference facts already present in the retained prefix, together with execution errors, through the counts $D^{(m)}_{r,k}$ and $E_{r,k}$, respectively.

We then compare each action category with the other choices at the same candidate location. Its relative advantage $A_m(c,a)$ is its mean return $Q_m(c,a)$ minus the mean $V_m(c)$ over all observed actions:
\begin{equation}
\label{eq:adv}
\begin{gathered}
Q_m(c,a)=\frac{1}{|\mathcal S_{m,a}(c)|}\!\!\sum_{(r,k)\in\mathcal S_{m,a}(c)}\!\!R^{(m)}_{r,k},
\\
V_m(c)=\sum_{a\in\mathcal A_c}p_m(a\mid c)\,Q_m(c,a),
\\
A_m(c,a)=Q_m(c,a)-V_m(c).
\end{gathered}
\end{equation}
\subsubsection{\textbf{Scoring and Selecting Resampling Locations}}
\label{sec:select-scoring}
We combine exploration diversity with differences in continuation effectiveness to prioritize resampling locations. To this end, we weight each category's entropy contribution by its absolute relative advantage, allowing return differences above and below the mean to contribute without cancellation. This gives \textbf{advantage-weighted action entropy}:
\begin{equation}
\label{eq:awae}
\awae_m(c)=\sum_{a\in\mathcal A_c}p_m(a\mid c)\log\frac{1}{p_m(a\mid c)}\bigl|A_m(c,a)\bigr|.
\end{equation}
For each question, we select the highest-scoring candidate location satisfying $\awae_m(c)\ge\eta$, where $\eta$ is the selection threshold. If none qualifies, we use entropy to guide exploration when return feedback is uninformative: among candidates whose sample returns are all equal and whose action entropy is positive, we choose the highest-entropy one.

At the selected location, trajectories may have different accumulated histories, so we next choose which prefix to reuse. We select the parent position $(r^*,k^*)$ by preferring prefixes with more acquired information and, among ties, fewer estimated tokens. Its complete parent prefix $h_{r^*,k^*}$ supplies the context for trajectory evolution in Section~\ref{sec:evolve}. Algorithm~\ref{alg:grft} summarizes the selection procedure.

\subsection{Iterative Trajectory Evolution}
\label{sec:evolve}

Each new trajectory can serve both as a candidate demonstration and as new evidence for allocating the remaining sampling budget. We therefore alternate generation from parent prefixes with graph updates, allowing the experience from one resampling attempt to guide the next. Figure~\ref{fig:overview}(c) illustrates this cycle and the final selection of demonstrations.

\subsubsection{\textbf{Reusing Accumulated Task Context}}
To avoid reacquiring information already present in the retained parent prefix, we retain the complete parent prefix $h_{r^*,k^*}$ selected in Section~\ref{sec:select} and generate a new suffix with the frozen generator:
\begin{equation}
\label{eq:graft}
s_m\sim P_\theta\bigl(\cdot\mid u,h_{r^*,k^*}\bigr),
\qquad
\tau_m^{+}=h_{r^*,k^*}\oplus s_m.
\end{equation}
Here, $s_m$ is the sampled suffix generated from the question $u$ and complete parent history, and $\oplus$ denotes concatenation. We call this operation \textbf{grafting}; reapplying it while updating the graph constitutes trajectory evolution.

\subsubsection{\textbf{Guiding Further Exploration}}
A new trajectory can inform future sampling even if its final answer is incorrect. Once it passes structural validation, we incorporate its observations into the graph and extend $\mathcal I_m$ with newly acquired relevant facts. Only actions from the parent position onward contribute new samples; copied prefix actions remain counted through their source trajectory. New samples update action frequencies, while new reference facts may also change the continuation returns of earlier samples. We therefore recompute Equations~\eqref{eq:pdist}--\eqref{eq:awae} for all candidate locations before selecting where to resume next.

The candidate set is initialized from the initial graph and updated after each successful graph incorporation. Existing candidates retain their identifiers and statistics, while newly exposed shared information and eligible source positions are added as new candidate locations. A location leaves the selection pool after generation and graph incorporation succeed, provided the observations of both the parent and new trajectory are complete. Let $m$ count all resampling attempts, including failures, and $n_m$ the newly incorporated trajectories. With attempt limit $M$, trajectory target $L$, and selected candidate $c_m^*$, exploration stops when
\begin{equation}
\label{eq:stop}
m\ge M\quad\text{or}\quad n_m\ge L\quad\text{or}\quad c_m^*=\varnothing.
\end{equation}
In the continuation-only setting, eligible prefixes may be exhausted before $L$ new trajectories are obtained.

\subsubsection{\textbf{Selecting Reliable Demonstrations}}
To convert the expanded pool into reliable training data, we apply the same admission criteria to initial and new trajectories: a correct final answer, direct tool evidence for the key answer chain, protocol validity, and a length compatible with the training context. Among admitted candidates, we retain the best trajectory per question under a fixed process-quality criterion $U$ for evidence-supported reasoning and search efficiency. We apply the supervised log-likelihood term in Equation~\eqref{eq:rft} to the selected demonstrations. Algorithm~\ref{alg:grft} in Appendix~\ref{app:algorithm} summarizes the full procedure.

\FloatBarrier
\section{Experimental Setup}
\label{sec:exp-setup}

\subsection{Datasets and Evaluation Metrics}
\label{sec:exp-data}
We evaluate our method on six long-horizon search benchmarks:
\begin{itemize}[leftmargin=*,topsep=3pt,itemsep=2pt,parsep=0pt]
  \item \textbf{Deep Search}: BrowseComp \citep{browsecomp} and BrowseComp-ZH \citep{BrowseComp-ZH} for the main evaluation, plus xBench-DeepSearch \citep{xbench} for component ablations; all require multi-step reasoning and tool use to gather information from the web.
  \item \textbf{Broad Search}: DeepSearchQA \citep{deepsearchqa} and WideSearch \citep{widesearch}, which evaluate information gathering across diverse sources.
  \item \textbf{Scientific Search}: Humanity's Last Exam (HLE) \citep{hle}.
\end{itemize}

We use item-level F1 for DeepSearchQA and WideSearch, and accuracy for the other main benchmarks. Following prior work~\cite{WebThinker,webexplorer}, we sample 200 queries from each benchmark for evaluation.

\subsection{Baselines}
\label{sec:exp-baseline}
We compare against three groups of baselines:
\begin{itemize}[leftmargin=*,topsep=3pt,itemsep=3pt,parsep=0pt]
  \item \textbf{Commercial Models}: We include large open-source and proprietary models as references for search performance: Claude-Opus-5, GPT-5.6-Sol, Kimi K3 \citep{kimik3}, GLM-5.3, and DeepSeek V4 Pro \citep{deepseekv4}.
  \item \textbf{Open-Source Search Agents}: We consider search agents trained with supervised fine-tuning or reinforcement learning, including MiroThinker-v1.0 \citep{mirothinker}, WebExplorer \citep{webexplorer}, WebSailor \citep{WebSailor}, OffSeeker \citep{offseeker} and AFM-WebAgent \citep{afm}.
  \item \textbf{Data Synthesis Variants}: Using the same queries, (1) \textbf{SFT} samples one complete trajectory and retains it if the final answer is correct; (2) \textbf{RFT} \citep{rft} samples $N$ independent complete trajectories and randomly retains one correct candidate; and (3) our \textbf{RFT+} variant uses an LLM judge to retain the highest-ranked correct candidate.
\end{itemize}
To ensure a fair comparison, RFT and RFT+ use $N=4$ independent rollouts, and \grft{} uses $K_{\mathrm{init}}=2$ initial trajectories and a budget of $K_{\mathrm{cont}}=2$ prefix continuations, yielding at most four candidates. 

\subsection{Implementation Details}
\label{sec:impl}
We use Qwen3-8B and Qwen3-14B \citep{qwen3} as the backbones for the search agents we train.
For data synthesis, we assemble 2,000 queries by combining questions from open-source datasets with newly constructed questions, and use GLM-5.2 as the teacher model to generate trajectories. 
We use $\lambda=0.5$ to balance answer correctness and information acquisition in the continuation return.
Following prior work, the agent is equipped with three tools: \texttt{search}, \texttt{visit}, and \texttt{python}.
We use Serper for web search and use Jina with summaries generated by the model under evaluation itself.
For benchmarks requiring model-based grading, we use Qwen3.6-35B-A3B as the LLM judge. All controlled experiments are run on eight NVIDIA H200 GPUs. Further implementation details are provided in Appendix~\ref{app:implementation}.

\FloatBarrier
\section{Experiment Results}
\label{sec:exp}
\subsection{Main Results}
\label{sec:exp-main}

To evaluate the effectiveness of our approach, we conduct experiments on five challenging search benchmarks, comparing \grft{} with baseline methods. Table~\ref{tab:main} highlights three findings:

\begin{table}[!t]
\caption{Overall performance on five search benchmarks (\%). Controlled variants report mean $\pm$ standard deviation over three runs; Avg. averages benchmark means.}
\label{tab:main}
\centering
\fontsize{9}{11}\selectfont
\renewcommand{\arraystretch}{1.12}
\setlength{\tabcolsep}{4pt}
\definecolor{scoreA}{HTML}{F7FAFB}
\definecolor{scoreB}{HTML}{E9F3F4}
\definecolor{scoreC}{HTML}{DCEBED}
\definecolor{scoreD}{HTML}{C9E0E3}
\definecolor{scoreE}{HTML}{A7D1D6}
\newcommand{\scorecell}[2]{%
  \ifdim #1pt < 10pt \cellcolor{scoreA}%
  \else\ifdim #1pt < 20pt \cellcolor{scoreB}%
  \else\ifdim #1pt < 40pt \cellcolor{scoreC}%
  \else\ifdim #1pt < 60pt \cellcolor{scoreD}%
  \else\cellcolor{scoreE}%
  \fi\fi\fi\fi #2}
\newcommand{\resultcell}[3][]{\scorecell{#2}{\mbox{#1{#2}\,{\fontsize{6.5}{8}\selectfont$\pm$#3}}}}
\resizebox{\textwidth}{!}{%
\begin{tabularx}{\textwidth}{>{\raggedright\arraybackslash}p{0.28\textwidth}c*{5}{>{\centering\arraybackslash}X}c}
\toprule
\multirow{2}{*}{\textbf{Model}} & \multirow{2}{*}{\textbf{Size}} & \multicolumn{2}{c}{\textbf{Deep Search}} & \multicolumn{2}{c}{\textbf{Broad Search}} & \shortstack{\textbf{Science}\\\textbf{Search}} & \multirow{2}{*}{\textbf{Avg.}} \\
\cmidrule(lr){3-4}\cmidrule(lr){5-6}\cmidrule(lr){7-7}
& & BC & BC-ZH & \shortstack{DeepSearch\\QA} & \shortstack{Wide\\Search} & HLE & \\
\midrule
\multicolumn{8}{l}{\textbf{\textit{Commercial Models}}} \\
Kimi K3 & -- & 91.20 & -- & 95.90 & 79.60 & 59.80 & -- \\
GLM-5.3 & -- & -- & -- & 94.70 & 82.70 & 62.50 & -- \\
DeepSeek V4 Pro 0813 & -- & 83.40 & -- & -- & -- & 60.00 & -- \\
Claude-Opus-5 & -- & 90.80 & -- & -- & -- & 64.70 & -- \\
GPT-5.6-Sol & -- & 92.20 & -- & 93.20 & 83.30 & 64.50 & -- \\
\midrule
\multicolumn{8}{l}{\textbf{\textit{Open-Source Search Agents}}} \\
Apodex-1.0-mini & 35B & 71.50 & 80.60 & 82.20 & 68.71 & 46.80 & 69.96 \\
XYZ-Aquila-mini & 35B & 78.80 & 82.90 & 89.50 & 80.80 & 51.10 & 76.62 \\
Iris-mini & 35B & 82.20 & 84.80 & 86.90 & 31.09 & 52.30 & 67.46 \\
\hdashline[3pt/3pt]
WebSailor-7B & 7B & 6.70 & 14.20 & 23.06 & 5.48 & -- & -- \\
AFM-WebAgent-7B-RL  & 7B & 5.80 & 2.50 & 11.48 & 1.80 & 15.60 & 7.44 \\
OffSeeker-8B-DPO  & 8B & 12.80 & 26.60 & 40.37 & 30.21 & 13.80 & 24.76 \\
WebExplorer-8B-RL  & 8B & 15.70 & 32.00 & 41.42 & 2.80 & 17.30 & 21.84 \\
MiroThinker-v1.0-8B  & 8B & 31.10 & 40.20 & 56.92 & 35.46 & 21.50 & 37.04 \\
\midrule
\multicolumn{8}{l}{\textbf{\textit{Data Synthesis Variants (Qwen3-8B)}}} \\
Qwen3-8B  & 8B & \resultcell{2.00}{0.00} & \resultcell{7.50}{2.18} & \resultcell{20.13}{1.14} & \resultcell{25.49}{0.71} & \resultcell{7.17}{0.76} & \scorecell{12.46}{12.46} \\
\quad + SFT &  & \resultcell{14.17}{0.76} & \resultcell{12.17}{2.57} & \resultcell{40.08}{1.87} & \resultcell{15.29}{2.84} & \resultcell{16.00}{2.29} & \scorecell{19.54}{19.54} \\
\quad + RFT ($N=4$) &  & \resultcell[\underline]{20.17}{0.29} & \resultcell[\underline]{19.17}{4.04} & \resultcell[\underline]{46.18}{1.84} & \resultcell{24.90}{2.58} & \resultcell[\underline]{16.50}{1.73} & \underline{\scorecell{25.38}{25.38}} \\
\quad + RFT+ ($N=4$, LLM select) &  & \resultcell{19.67}{0.76} & \resultcell{17.33}{3.01} & \resultcell{41.82}{2.01} & \resultcell[\textbf]{27.98}{2.68} & \resultcell{14.00}{2.18} & \scorecell{24.16}{24.16} \\
\quad + \grft{} (Ours) &  & \resultcell[\textbf]{21.17}{0.29} & \resultcell[\textbf]{21.00}{4.27} & \resultcell[\textbf]{47.78}{2.32} & \resultcell[\underline]{26.49}{2.83} & \resultcell[\textbf]{20.67}{2.75} & \textbf{\scorecell{27.42}{27.42}} \\
\midrule
\multicolumn{8}{l}{\textbf{\textit{Data Synthesis Variants (Qwen3-14B)}}} \\
Qwen3-14B \citep{qwen3} & 14B & \resultcell{3.17}{0.58} & \resultcell{12.50}{2.29} & \resultcell{25.94}{1.37} & \resultcell{27.77}{2.52} & \resultcell{8.83}{0.76} & \scorecell{15.64}{15.64} \\
\quad + SFT &  & \resultcell{22.00}{0.87} & \resultcell{23.33}{2.31} & \resultcell{51.98}{1.90} & \resultcell{28.68}{2.46} & \resultcell{21.67}{0.76} & \scorecell{29.53}{29.53} \\
\quad + RFT ($N=4$) &  & \resultcell{29.83}{1.04} & \resultcell[\underline]{29.33}{1.89} & \resultcell[\underline]{57.84}{1.89} & \resultcell{37.11}{2.64} & \resultcell[\textbf]{26.17}{1.04} & \scorecell{36.06}{36.06} \\
\quad + RFT+ ($N=4$, LLM select) &  & \resultcell[\underline]{30.33}{1.44} & \resultcell{28.83}{2.75} & \resultcell{55.09}{1.97} & \resultcell[\underline]{40.91}{2.73} & \resultcell[\underline]{26.00}{1.32} & \underline{\scorecell{36.23}{36.23}} \\
\quad + \grft{} (Ours) &  & \resultcell[\textbf]{31.17}{1.26} & \resultcell[\textbf]{31.17}{1.61} & \resultcell[\textbf]{59.53}{1.87} & \resultcell[\textbf]{45.23}{2.17} & \resultcell[\textbf]{26.17}{0.76} & \textbf{\scorecell{38.65}{38.65}} \\
\bottomrule
\end{tabularx}
}
\end{table}

\textbf{(1) Performance relative to commercial search agents.}
Although SFT raises average scores from 12.46 to 19.54 for Qwen3-8B and from 15.64 to 29.53 for Qwen3-14B, both compact backbones and RL-based agents such as AFM-WebAgent-7B-RL and WebExplorer-8B-RL remain substantially behind commercial references, leaving headroom for improved trajectory synthesis.

\textbf{(2) Gains beyond conventional rejection sampling.}
With the same four-candidate budget, \grft{} outperforms SFT on all five benchmarks for both backbones. Average scores rise from 19.54 to 27.42 for Qwen3-8B and from 29.53 to 38.65 for Qwen3-14B, gains of 7.88 and 9.12 points. Against RFT, it improves all five Qwen3-8B benchmarks and four Qwen3-14B benchmarks, tying on HLE; average gains of 2.04 and 2.59 points at lower synthesis cost demonstrate improved efficiency.

\textbf{(3) Effect of trajectory evolution.}
Compared with RFT+, which ranks correct candidates with an LLM, \grft{} improves average scores by 3.26 points for Qwen3-8B and 2.42 points for Qwen3-14B, winning on four of five and all five benchmarks, respectively. RFT+ changes the average relative to RFT by only $-1.22$ points on Qwen3-8B and $+0.17$ on Qwen3-14B, suggesting that ranking complete trajectories cannot fully replace cross-trajectory experience and graph-guided evolution.

\subsection{Synthesis Efficiency and Budget Scaling}
\label{sec:exp-efficiency}
\begin{figure}[!t]
\centering
\includegraphics[width=\linewidth]{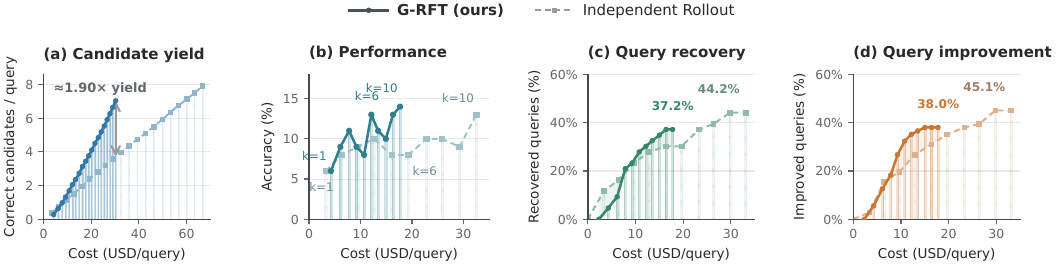}
\caption{\textbf{Budget scaling analysis} from four perspectives: (a) Correct new candidates per query. (b) Downstream BC accuracy of fine-tuned Qwen3-8B models using synthesized data. (c) Recovery of initially unsolved queries. (d) Strict improvement of all queries.}
\label{fig:efficiency}
\end{figure}

To study whether scaling yields useful exploration, we compare \grft{} with RFT (Independent Rollout) across synthesis rounds and cumulative cost; Figure~\ref{fig:efficiency} reports four views of this scaling behavior.

\begin{figure}[!t]
\centering
\includegraphics[width=0.83\linewidth]{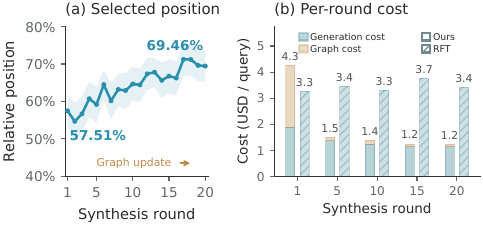}
\Description{Left: mean continuation position relative to the parent trajector  y over completed synthesis rounds; Right: per-query synthesis cost at selected rounds $k\in\{1,5,10,15,20\}$. }
\caption{\textbf{Evolution of continuation positions and per-round cost.}
(a) Mean continuation position.
(b) Per-round synthesis cost at selected rounds.}
\label{fig:continuation-locations}
\end{figure}

\textbf{(1) Candidate generation efficiency.}
We first measure the number of correct new candidate trajectories (have correct final answer) produced per query. As shown in Figure~\ref{fig:efficiency}(a), at comparable costs around $\$30$/query, \grft{} produces 7.04 correct candidates per query, compared with approximately 3.71 for Independent Rollout, or about $1.9\times$ as many. This advantage comes from prefix reuse, which avoids reacquiring intermediate information already obtained by another rollout for the same query.

\textbf{(2) Downstream scaling.}
For each completed synthesis round, we apply the same filtering rules, retain at most one trajectory per query, and fine-tune Qwen3-8B under identical settings. Figure~\ref{fig:efficiency}(b) shows BrowseComp accuracy across rounds. At comparable costs, \grft{} achieves substantially stronger downstream performance than Independent Rollout. Even when the latter is given roughly twice our budget, it still fails to match \grft{}. This demonstrates that graph-guided trajectory evolution can substantially improve downstream performance under limited budgets.

\textbf{(3) Query recovery.}
We then consider queries for which none of the initial trajectories is correct, which may indicate greater query difficulty. As shown in Figure~\ref{fig:efficiency}(c), at very small budgets, neither method recovers many correct trajectories. As the rollout budget increases, both methods achieve substantial recovery, with our method recovering correct trajectories more quickly on these queries, indicating that prefix reuse also lets us explore the search space efficiently and recover correct answers for initially unsolved queries.

\textbf{(4) Trajectory quality improvement.}
We also analyze, on a per-query basis, whether trajectory evolution improves the quality of the trajectory ultimately used for training. At smaller budgets, our trend is similar to that of Independent Rollout. As the budget increases, Independent Rollout gradually exhausts the space of new explorations it can discover, whereas our method continues to improve the quality of these trajectories.

\subsection{Evolution of Continuation Positions}
\label{sec:exp-continuation-locations}

To understand how exploration changes as cross-trajectory experience
accumulates, we analyze the parent positions selected by \grft{} over
successive completed synthesis rounds. We measure each parent position relative to its parent trajectory across successive rounds using interaction turn position.
As shown in Figure~\ref{fig:continuation-locations}(a), parent positions shift
toward later parts of the parent trajectories on average. Across these queries, the
mean relative position increases from 57.51\% at the first completed continuation
to 69.46\% at the twentieth, a gain of 11.95 percentage points. This suggests that as the graph accumulates experience, the earlier parts of the trajectories become largely explored, while the agent’s errors, failures, and uncertainties tend to concentrate in later stages. Consequently, subsequent exploration increasingly focuses on the latter parts of the trajectories.

\subsection{Ablation Study}
\label{sec:exp-ablation}
We ablate graph-guided location selection and iterative graph updates on BC and xBench-DeepSearch using Qwen3-8B. Table~\ref{tab:component-ablation} reports the results.

\textbf{(1) Contribution of graph-guided location selection.}
To isolate location selection, we replace graph guidance with random continuation from either the first or the second half of the parent trajectory. 
Both random-continuation variants outperform SFT on both benchmarks, showing that prefix reuse is already useful. However, no fixed half is consistently better: second-half sampling improves BC accuracy from 18.00 to 20.33 but reduces xBench accuracy from 22.67 to 19.33. The second-half variant is close to RFT on BC (20.33 vs.~20.17), while both random variants fall below full \grft{} on both benchmarks. Graph guidance therefore contributes beyond prefix reuse or a fixed preference for later positions. Full \grft{} also uses more evaluation-time tool calls, so these accuracy gains do not imply lower inference cost.

\textbf{(2) Contribution of iterative graph updates.}
To isolate iterative feedback, we remove graph updates after each rollout while keeping the rest of the procedure unchanged. Removing graph updates reduces accuracy from 21.17 to 19.50 on BC and from 23.33 to 20.33 on xBench. Because this variant still performs continuation from existing prefixes, the drop isolates the value of incorporating newly generated experience into the graph. Without these updates, later rollouts cannot revise the priorities of the remaining locations using newly acquired information, weakening the adaptive exploration process. Together, the ablations show that the gain of \grft{} comes from both selecting informative continuation locations and continuously feeding new trajectory evidence back into the graph.

\begin{table}[!t]
\caption{\textbf{Component ablations (Qwen3-8B).} Mean $\pm$ std.\ over three runs; \#Tool: evaluation-time tool calls per question.}
\label{tab:component-ablation}
\centering
\small
\renewcommand{\arraystretch}{1.05}
\setlength{\tabcolsep}{1.5pt}
\newcommand{\ablstat}[2]{\mbox{#1\,{\fontsize{8}{9}\selectfont$\pm$#2}}}
\definecolor{oursbg}{HTML}{D5E8EC}
\definecolor{oursink}{HTML}{245D70}
\definecolor{accA}{HTML}{99C5CD}
\definecolor{accB}{HTML}{CEE5E9}
\definecolor{accC}{HTML}{EAF3F5}
\definecolor{toolA}{HTML}{99C5CD}
\definecolor{toolB}{HTML}{CEE5E9}
\definecolor{toolC}{HTML}{EAF3F5}
\newcommand{\accA}[1]{\cellcolor{accA}\textbf{#1}}
\newcommand{\accB}[1]{\cellcolor{accB}#1}
\newcommand{\accC}[1]{\cellcolor{accC}#1}
\newcommand{\toolA}[1]{\cellcolor{toolA}#1}
\newcommand{\toolB}[1]{\cellcolor{toolB}#1}
\newcommand{\toolC}[1]{\cellcolor{toolC}#1}
\begin{tabularx}{\linewidth}{@{}>{\raggedright\arraybackslash}p{.28\linewidth}*{4}{>{\centering\arraybackslash}X}@{}}
\toprule
\multirow{2}{*}{Variant} & \multicolumn{2}{c}{BC} & \multicolumn{2}{c}{xBench-DeepSearch} \\
\cmidrule(lr){2-3}\cmidrule(l){4-5}
& Acc.$\uparrow$ & \#Tool & Acc.$\uparrow$ & \#Tool \\
\midrule
\rowcolor{oursbg}
\textbf{\textcolor{oursink}{\grft{} (Full)}} & \accA{\ablstat{21.17}{0.29}} & \toolC{\ablstat{124.90}{3.48}} & \accA{\ablstat{23.33}{1.53}} & \toolC{\ablstat{79.33}{2.23}} \\
Random (1st half) & \accC{\ablstat{18.00}{2.18}} & \toolC{\ablstat{116.70}{6.00}} & \accB{\ablstat{22.67}{2.31}} & \toolC{\ablstat{78.55}{6.44}} \\
Random (2nd half) & \accB{\ablstat{20.33}{2.31}} & \toolB{\ablstat{93.29}{4.85}} & \accC{\ablstat{19.33}{5.69}} & \toolB{\ablstat{67.43}{6.21}} \\
w/o graph updates & \accC{\ablstat{19.50}{1.73}} & \toolB{\ablstat{94.12}{0.98}} & \accB{\ablstat{20.33}{4.04}} & \toolB{\ablstat{64.46}{4.94}} \\
\midrule
\multicolumn{5}{@{}l}{\textit{Training-data baselines (Qwen3-8B-Based)}} \\
SFT & \accC{\ablstat{14.17}{0.76}} & \toolA{\ablstat{73.29}{3.29}} & \accC{\ablstat{13.33}{1.15}} & \toolA{\ablstat{52.21}{4.64}} \\
RFT (N=4) & \accB{\ablstat{20.17}{0.29}} & \toolB{\ablstat{97.92}{3.51}} & \accB{\ablstat{22.33}{5.13}} & \toolB{\ablstat{67.80}{11.13}} \\
RFT+ (LLM select) & \accC{\ablstat{19.67}{0.76}} & \toolB{\ablstat{97.78}{2.76}} & \accC{\ablstat{22.67}{2.08}} & \toolB{\ablstat{64.87}{5.08}} \\
\bottomrule
\end{tabularx}
\end{table}

\subsection{Trajectory Comparison with RFT}
\label{sec:exp-trajectory-quality}
\begin{figure}[!t]
\centering
\includegraphics[width=0.83\linewidth]{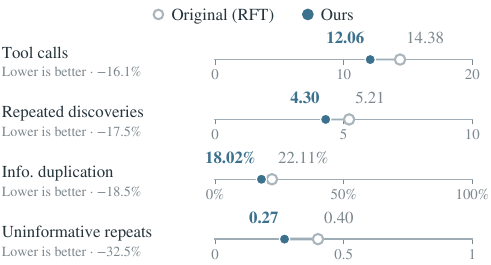}
\caption{Paired comparison of original parent suffixes and selected continuation suffixes.}
\label{fig:trajectory-quality}
\end{figure}

To explore why \grft{} can produce better trajectories than RFT, we compare each selected continuation with the original suffix of the same parent trajectory for the same query. As shown in Figure~\ref{fig:trajectory-quality}, selected continuations use fewer tool calls on average (12.06 versus 14.38), reacquire fewer facts already present in the parent prefix (4.30 versus 5.21), and have a lower relevant-information duplication rate relative to that prefix (18.02\% versus 22.11\%). Repetitions without new textual evidence also decrease from 0.40 to 0.27. Together, these results indicate that trajectory evolution produces higher-quality continuations: it reuses information already gathered in the parent prefix and directs subsequent tool interactions toward less redundant search.

\FloatBarrier
\section{Related Work}
\label{sec:related}

\subsection{Training Data for Search Agents}
\label{sec:related-data}

Search agents have progressed from integrating retrieval into multi-step reasoning \citep{webgpt,Search-o1,webwalker} to learning interactive search policies through reinforcement learning \citep{Search-R1,r1-searcher,deepresearcher}. Recent systems combine synthesized trajectories, supervised cold starts, and reinforcement learning to train long-horizon agents \citep{webdancer,WebSailor,tongyi-dr}. Rejection sampling and self-training provide demonstrations by generating and filtering candidate solutions \citep{rft,restem,star}, while process rewards and step-level credit assignment improve candidate evaluation and training supervision \citep{prm,abseeker}. However, the standard whole-trajectory sample-and-filter pipeline generates each candidate from the question, repeatedly reacquiring intermediate information already obtained by earlier rollouts for the same question. \grft{} improves this synthesis stage by preserving complete prefixes and directing local generation with experience from existing trajectories, while keeping the generator fixed.

\subsection{Guided Trajectory Exploration}
\label{sec:related-exploration}

Intermediate-state branching and prefix reuse enable selective exploration of alternative continuations. ARPO and AEPO use token entropy to guide branching during RL training \citep{arpo,aepo}. More recent approaches exploit local continuation for repair and synthesis: Search-R2 diagnoses errors before truncating and regenerating trajectories \citep{searchr2}, WebSynthesis performs MCTS in a learned web world model \citep{websynthesis}, and TOFFEE combines search with prefix reuse across tasks in the same data environment \citep{toffee}. However, prefix reuse alone does not turn the actions and outcomes observed across different search paths into evidence for where to explore next. \grft{} aligns these decisions through shared information in a cross-trajectory information graph and uses advantage-weighted action entropy to combine empirical action diversity with return differences. Newly generated trajectories update this evidence, so subsequent resampling locations adapt to accumulated exploration experience.

\Needspace{12\baselineskip}
\section{Conclusion}
\label{sec:conclusion}

We introduce \grft{}, a graph-guided trajectory synthesis framework that combines prefix reuse with adaptive exploration for long-horizon search agents. \grft{} organizes cross-trajectory experience into an information graph and uses advantage-weighted action entropy to guide trajectory evolution at candidate resampling locations. Experiments on challenging search benchmarks show improved downstream agent performance over conventional rejection sampling, alongside higher yields of correct trajectories at comparable costs as synthesis scales. Overall, \grft{} provides a practical and scalable approach to constructing high-quality agent training data by reusing accumulated task-solving progress and adapting exploration to newly acquired experience.

\FloatBarrier
\begingroup
\setlength{\bibsep}{2pt}
\bibliographystyle{flashrsi-abbrvnat}
\bibliography{references}
\endgroup

\clearpage
\appendix
\section{Algorithm Workflow}
\label{app:algorithm}

Algorithm~\ref{alg:grft} summarizes \grft{} for one question, from graph construction to the demonstration retained for fine-tuning. The generator remains frozen. Candidate resampling locations are initialized from the initial graph and require support from at least two trajectories. After each successful incorporation, the candidate registry is updated: shared nodes linked to identical eligible source-position sets retain the same candidate identifier, while newly eligible locations are added. New trajectories update the evidence and scores of existing candidates. The set $E$ records retired candidate identifiers, while $P$ records attempted parent prefixes to prevent regenerating the same continuation context.

\begin{algorithm}[H]
\SetAlFnt{\small}
\SetCommentSty{emph}
\SetAlgoLined
\DontPrintSemicolon
\KwIn{question $u$, frozen generator $\pi_\theta$, initial pool $\mathcal T_0$, threshold $\eta$, continuation return weight $\lambda$, attempt limit $M$, generation target $L$, mode $b$, fixed process-quality criterion $U$}
\KwOut{expanded pool $\mathcal T$, graph $G$, selected demonstration $\tau^*$}
$\mathcal T\leftarrow\mathcal T_0$; $G\leftarrow\textsc{BuildInformationGraph}(u,\mathcal T_0)$\;
$\mathcal K\leftarrow\textsc{RegisterLocations}(G)$; $E,P\leftarrow\varnothing$; $m,n\leftarrow0$\;
\While{$m<M$ and $n<L$}{
  $\mathcal B\leftarrow\textsc{AvailableLocations}(G,\mathcal T,\mathcal K,E,P)$\;
  \ForEach{$c\in\mathcal B$}{
    $S\leftarrow\textsc{EligibleSamples}(c)$ \tcp*{exclude copied-prefix actions}
    $\mathcal A_c\leftarrow\textsc{ClassifyActions}(S)$\;
    Compute $p_m,R^{(m)},Q_m,V_m,A_m,\awae_m(c)$ using Equations~\eqref{eq:pdist}--\eqref{eq:awae}\;
  }
  $c_m^*\leftarrow\textsc{SelectLocation}(\mathcal B,\eta)$\;
  \lIf{$c_m^*=\varnothing$ and $n=0$}{$c_m^*\leftarrow\textsc{Fallback}(G,\mathcal T,P,b)$}
  \lIf{$c_m^*=\varnothing$}{\textbf{break}}
  $h\leftarrow\textsc{SelectParentPrefix}(c_m^*,P)$\;
  $P\leftarrow P\cup\{\textsc{Hash}(h)\}$\;
  $(\tau^+,G')\leftarrow\textsc{TryGraftAndIncorporate}(\pi_\theta,u,h,G)$\;
  \If{generation and graph incorporation succeed}{
    $\mathcal T\leftarrow\mathcal T\cup\{\tau^+\}$; $G\leftarrow G'$; $n\leftarrow n+1$\;
    $\mathcal K\leftarrow\textsc{UpdateLocations}(\mathcal K,G)$\;
    \lIf{parent and child observations are complete}{$E\leftarrow E\cup\textsc{AssociatedLocations}(c_m^*,G,\mathcal K)$}
  }
  $m\leftarrow m+1$ \tcp*{including failed attempts}
}
$\mathcal C\leftarrow\{\tau\in\mathcal T:\Adm(\tau)\}$; $\tau^*\leftarrow\varnothing$\;
\lIf{$\mathcal C\ne\varnothing$}{$\tau^*\leftarrow\arg\max_{\tau\in\mathcal C}U(\tau)$}
\Return $\mathcal T,G,\tau^*$\;
\caption{\grft{} for a single question. The selected demonstration is empty when no trajectory passes final admission; ties in $U$ are resolved deterministically.}
\label{alg:grft}
\end{algorithm}

\textsc{SelectLocation} chooses the highest-scoring available location satisfying $\awae_m(c)\ge\eta$. If none qualifies, it selects the highest-entropy unexplored location with positive action entropy and equal sample returns. Parent selection prefers more acquired information and then fewer estimated tokens, with deterministic tie-breaking. Before the first graph incorporation, an initial fallback uses a valid repair or coverage prefix; mode $b$ permits ROOT only when full-trajectory resampling is enabled. Locations with unresolved observation coverage are deferred, and their identifiers retire only after complete incorporation. Failed attempts consume budget. Final admission and the fixed process-quality criterion $U$ apply to the combined initial and new pool.

\section{Implementation Details of \grft{}}
\label{app:implementation}

\subsection{Detail Settings}
Fact extraction uses \texttt{DeepSeek-v4.1-flash}. Semantic similarity uses \texttt{Qwen3-Embedding-4B}: after L2 normalization, we rank information nodes by cosine similarity and retain the top-50 nearest neighbors as comparison candidates. Bidirectional entailment uses \texttt{ModernBERT-large-nli}. We take the smaller of the two directional entailment probabilities and merge two information statements when this value is at least $0.4$. Action classification also uses \texttt{DeepSeek-v4.1-flash}. When a prediction is uncertain or action classifications disagree, we perform one additional review. Candidate groups that remain unresolved or have incomplete extraction are excluded from scoring. Conflict nodes retain their evidence links but are excluded from the reward reference set and the continuation-anchor pool.

\subsection{Relevant Reference Facts}
We initialize the relevant reference-fact set \(\mathcal{I}_0\) from the initial trajectories. After each successfully incorporated trajectory, we apply the same fact-extraction and filtering procedure to its tool observations and add newly discovered, conflict-free facts to the current set. Thus, \(\mathcal{I}\) is updated incrementally during trajectory evolution rather than fixed after initialization. Facts are deduplicated and aligned through the information graph; unresolved or conflicting statements are excluded from the reward reference set. At each resampling step, the continuation returns and candidate-location scores are recomputed using the current graph and reference-fact set. The procedure uses no benchmark reference answers, hidden test labels, or manually specified answer chains for graph construction, location scoring, or trajectory generation. Ground-truth answers are used only for final-answer admission.

\subsection{Admission and Process Quality}
A trajectory is admitted for final training only if its final answer is correct, its interaction protocol is valid, and its serialized length satisfies the context constraint. For newly generated trajectories, correctness is judged from the question, the ground-truth reference answer, and the final complete response; explicit aliases and semantically equivalent answers are accepted. Original trajectories retain their existing correctness labels. Direct tool evidence requires tool observations to explicitly support the corresponding claims, together with locatable and verifiable verbatim excerpts. Protocol validation requires parseable tool arguments, matched tool calls and returns, no unfinished calls, and termination with a complete final answer. Training uses complete trajectories: after serialization, each sequence must be at most 327{,}680 tokens, and overlong trajectories are rejected rather than truncated.

The process-quality criterion $U$ scores evidence, logical reasoning, instruction following, and search efficiency, each on a $0$--$4$ scale. Candidates are compared first by the sum of the first three scores and then by the efficiency score. RFT samples four original trajectories and selects one at random. RFT+ applies an LLM judge to the same four original trajectories and selects the highest-quality one. \grft{} applies exactly the same LLM-judge rule to its candidate pool and selects the highest-quality trajectory.

\section{Experimental Details}
\label{app:experimental-details}
\subsection{Evaluation Metrics}
\label{app:metrics}
We use benchmark-specific answer evaluation. For BrowseComp, BrowseComp-ZH, and HLE, the answer judge receives the question, reference answer, and final model answer, and checks semantic or numerical equivalence while requiring all parts of a multi-part answer. For xBench-DeepSearch \citep{xbench}, we use the DeepSearch-2510 adapter and its reference-answer alignment prompt; exact-matchable answers use deterministic matching before the unified Qwen3.6-35B-A3B judge is applied.

For DeepSearchQA, the judge matches ground-truth answer items and counts missed and extra items; we report macro F1 over questions. For WideSearch, the official evaluator performs table parsing, key alignment, and exact, fuzzy, and LLM-based cell matching; we report macro item-level F1 over questions. Row F1 and strict whole-table success are auxiliary metrics.

\subsection{Experiment Details}
\label{app:experiment-details}
\paragraph{Trajectory synthesis.} We synthesize training trajectories from 2,000 queries using GLM-5.2 as the teacher model. The main \grft{} setting starts with two initial trajectories and allows up to two additional prefix-based continuations per question. Its maximum of four candidates matches the $N=4$ budget used by RFT and RFT+.
We use $\lambda=0.5$ to balance answer correctness and information acquisition. The trained agents use Qwen3-8B or Qwen3-14B \citep{qwen3} with three tools: Serper-backed search, Jina-backed page retrieval with summaries generated by the model under evaluation, and a restricted Python environment.

\paragraph{Inference.} Ordinary research requests use temperature $1.0$, top-$p$ $0.95$, a maximum of 16K generated tokens per turn, and a 320K-token context window. Prompting, tool use, filtering, and evaluation settings are fixed across methods. Inference uses vLLM~\citep{vllm} as the backend.

\subsection{Baseline Details}
\label{app:baselines}
\paragraph{Reference models.} We compare with commercial references Kimi K3 \citep{kimik3}, GLM-5.3, DeepSeek V4 Pro 0813 \citep{deepseekv4}, Claude-Opus-5, and GPT-5.6-Sol, and open-source search agents WebSailor-7B \citep{WebSailor}, AFM-WebAgent-7B-RL \citep{afm}, OffSeeker-8B-DPO \citep{offseeker}, WebExplorer-8B-RL \citep{webexplorer}, and MiroThinker-v1.0-8B \citep{mirothinker}.

\paragraph{Controlled synthesis baselines.} \textbf{SFT} retains one correct complete trajectory per query. \textbf{RFT} \citep{rft} samples $N=4$ complete trajectories and randomly retains one correct candidate, while our \textbf{RFT+} variant uses an LLM judge to select the highest-ranked correct candidate from the same samples. In budget-scaling experiments, \textbf{Independent Rollout} generates every additional trajectory from the question from scratch. All synthesis variants use identical filtering, downstream fine-tuning, and evaluation settings.

\subsection{Cost Accounting}
\label{app:cost-analysis}

Table~\ref{tab:synthesis-cost} verifies the realized all-in synthesis cost per query for the main matched-budget setting over the same 2,000 training queries. The accounting includes the complete synthesis pipeline for each method, including trajectory generation, tool calls, graph construction and updates, and trajectory selection. The costs for RFT+ and \grft{} include judge-based trajectory selection.

\begin{table}[!t]
\caption{Synthesis cost per query in the main matched-budget setting. }
\label{tab:synthesis-cost}
\centering
\begin{tabular}{@{}lr@{}}
\toprule
Method & \shortstack{Cost/query\\(USD)} \\
\midrule
SFT & 5.785 \\
RFT & 23.296 \\
RFT+ & 23.603 \\
\grft{} (Ours) & 22.658 \\
\bottomrule
\end{tabular}
\end{table}

The three multi-candidate variants have closely matched realized costs: \grft{} uses 97.26\% of the RFT cost and 96.00\% of the RFT+ cost. Thus, the main performance comparison is not explained by a larger synthesis budget for \grft{}. SFT has a lower cost because it uses a single-trajectory generation budget and is therefore not part of this matched multi-candidate comparison.

\section{Additional Backbone Comparisons}
\label{app:backbone-comparison}

Table~\ref{tab:backbone-comparison} compares Qwen3-14B and Qwen3-30B-A3B \citep{qwen3}, as well as Qwen3.5-9B, before and after \grft{} fine-tuning on BC and xBench-DeepSearch. Across all three backbones, \grft{} increases mean accuracy on both benchmarks, accompanied by higher average tool use.

\begin{table}[!t]
\caption{Additional backbone comparisons. }
\label{tab:backbone-comparison}
\centering
\small
\setlength{\tabcolsep}{3pt}
\newcommand{\backboneresult}[3][]{\mbox{#1{#2}\,{\scriptsize$\pm$#3}}}
\renewcommand{\arraystretch}{1.15}
\begin{tabular*}{0.86\linewidth}{@{\extracolsep{\fill}}lcccc@{}}
\toprule
\multirow{2}{*}{Setting} & \multicolumn{2}{c}{BC} & \multicolumn{2}{c}{xBench-DeepSearch} \\
\cmidrule(lr){2-3}\cmidrule(lr){4-5}
& Acc. & \#Calls & Acc. & \#Calls \\
\midrule
\multicolumn{5}{l}{\textbf{Qwen3-14B}} \\
Base & \backboneresult{3.17}{0.58} & \backboneresult{1.98}{0.09} & \backboneresult{12.67}{3.79} & \backboneresult{2.90}{0.08} \\
\grft{} & \backboneresult[\textbf]{31.17}{1.26} & \backboneresult{103.32}{1.45} & \backboneresult[\textbf]{38.67}{4.93} & \backboneresult{63.13}{5.26} \\
\midrule
\multicolumn{5}{l}{\textbf{Qwen3-30B-A3B}} \\
Base & \backboneresult{0.83}{0.76} & \backboneresult{0.64}{0.11} & \backboneresult{6.00}{1.00} & \backboneresult{1.68}{0.28} \\
\grft{} & \backboneresult[\textbf]{23.00}{1.32} & \backboneresult{114.97}{2.03} & \backboneresult[\textbf]{21.33}{2.08} & \backboneresult{88.73}{2.94} \\
\midrule
\multicolumn{5}{l}{\textbf{Qwen3.5-9B}} \\
Base & \backboneresult{34.67}{2.57} & \backboneresult{64.02}{1.13} & \backboneresult{43.00}{3.46} & \backboneresult{36.51}{9.10} \\
\grft{} & \backboneresult[\textbf]{45.67}{2.08} & \backboneresult{68.67}{2.17} & \backboneresult[\textbf]{45.33}{3.51} & \backboneresult{47.58}{7.47} \\
\bottomrule
\end{tabular*}
\end{table}

\clearpage
\end{document}